\documentclass[letterpaper,journal]{IEEEtran}
\usepackage{amsmath,amsfonts,amssymb}
\usepackage{array,booktabs,stfloats,graphicx,cite}
\usepackage{microtype}
\usepackage[hidelinks]{hyperref}
\hypersetup{pdftitle={Cross-View Semantic Multi-Object Tracking}}
\begin{document}
\title{Complementary Views, Unified Descriptions: Cross-View Semantic Multi-Object Tracking}
\author{Jiaqi Li, Yuan Zhou, Bokai Cui, and Qixiang Li\thanks{The authors are with the School of Electrical and Information Engineering, Tianjin University, Tianjin, China.}}
\markboth{Cross-View Semantic Multi-Object Tracking}{Cross-View Semantic Multi-Object Tracking}
\maketitle

\begin{abstract}
Cross-view multi-object tracking links a pedestrian's locations across cameras and over time. A trajectory tells us where a person went, but a numerical identity says little about what the person wore or carried. We introduce Cross-View Semantic Multi-Object Tracking (Cross-View SMOT), in which the tracker maintains a single natural-language description for each global identity. Different cameras can reveal details that remain hidden throughout an individual track. To study how these observations complement one another, we construct a benchmark covering 14 scenes and 64 camera streams. It contains 1,186 camera-specific trajectories, 543 human-verified descriptions and 4,072 labeled attribute values. We propose MuSTrack, which maintains two representations of each pedestrian. A tracking prototype links detections across cameras and time. A semantic prototype retains visual details in a set of learned slots. Each slot weights the views according to observation quality and the relevance of their content. A Transformer decoder attends to both prototypes to describe the pedestrian. With three views, MuSTrack improves upon the best single view on all four description metrics, raising CIDEr from 0.2984 to 0.3269.
\end{abstract}

\section{Introduction}
\label{sec:introduction}
\IEEEPARstart{C}{ross-view} multi-object tracking (CVMOT) localizes pedestrians in synchronized video streams and assigns each person a consistent identity across cameras and over time~\cite{xu2016multiview,gan2021mvmhat,hao2024divotrack,zhen2026gmt}. Consider a person carrying a white tote bag through a crowded square. A tracker can show where the person entered the square, which cameras recorded the passage and when the person left. An operator looking for the pedestrian with the white bag still has to inspect the footage to identify the relevant trajectory. A description attached to that trajectory would make the connection explicit. Such a link between location and appearance is useful in surveillance, interactive video analysis and human--robot interaction.

We introduce \emph{cross-view semantic multi-object tracking} (Cross-View SMOT). Given synchronized video streams, the system tracks all pedestrians and maintains one natural-language description per global identity. The set of cameras observing a person can change from frame to frame. The description stays with the person as local trajectories begin and end, and the system can revise it as new observations arrive.

In single-view semantic multi-object tracking (SMOT), a model can accumulate information along a trajectory to describe an individual~\cite{li2024beyond,liao2026generative}. A few more frames may reveal an object briefly hidden by a passerby. Yet a camera on one side of a pedestrian may never show a bag carried on the opposite side. To include that detail in the description, the system must recognize the same person in a second camera and retain what it sees there.

The most informative view can also depend on the detail of interest. A close view may reveal the pattern on a jacket while cropping out the person's shoes. A more distant view may show the entire outfit. Selecting the sharpest crop once for the whole description would discard useful information from the other camera. This observation motivates a separate choice of views for different parts of the visual representation.

We build our benchmark from the synchronized videos of DIVOTrack~\cite{hao2024divotrack}, MvMHAT~\cite{gan2021mvmhat} and CAMPUS~\cite{xu2016multiview}. Across 14 scenes, 64 camera streams provide 1,186 camera-specific trajectories for 543 annotated identities. Of these trajectories, 83.4\% belong to pedestrians observed in multiple views. Annotators review images across cameras to verify each description and the associated attributes. The resulting corpus contains 10,696 words, with a mean of 19.7 words per description.

We propose MuSTrack to combine these observations. It extends CrossMOT~\cite{hao2024divotrack} with a persistent tracking prototype that helps reconnect interrupted tracks. For each identity, a second prototype stores semantic information in a set of slots. The model first relates visual tokens within a crop and then exchanges information across views at corresponding slots. Quality and content routing determines how much each camera contributes to each slot, taking account of both the reliability of the crop and the visual content of the token. A Transformer decoder draws on the tracking prototype and the updated semantic slots to describe the person.

Our contributions are threefold.
\begin{itemize}
\item We introduce Cross-View SMOT, which requires a single identity and a unified natural-language description for each pedestrian across cameras and time.
\item We construct a benchmark with 1,186 camera-specific trajectories, 543 human-verified identity-level descriptions and 4,072 attribute values across 11 fields.
\item We propose MuSTrack, which uses quality and content routing to weight each view separately for each semantic memory slot. Its decoder attends to both tracking and semantic prototypes.
\end{itemize}

\section{Related Work}
\label{sec:related-work}
\subsection{Cross-View Multi-Object Tracking}
\label{ssec:cross-view-multi-object-tracking}
Within a camera, motion provides a useful cue for associating detections between adjacent frames~\cite{bewley2016sort}. DeepSORT~\cite{wojke2017deepsort} adds an appearance metric to help link detections across interruptions. FairMOT~\cite{zhang2021fairmot} learns detection and re-identification features together, while MOTR~\cite{zeng2022motr} propagates track queries between frames. Across cameras, the same person can appear at unrelated image coordinates and from opposite directions. With calibrated cameras, trackers can relate observations on a common ground plane~\cite{xu2016multiview,teepe2024earlybird,yamane2025mvtrajecter}.

MvMHAT~\cite{gan2021mvmhat} uses the symmetry and transitivity of matches to learn temporal and cross-view associations without identity labels. CrossMOT~\cite{hao2024divotrack} learns separate embeddings for these tasks. A local identity supplies supervision for matching within one video, and an identity shared across cameras supplies supervision for cross-view matching. We retain this distinction when constructing a persistent representation for each global identity.

A global trajectory can span several local tracks even within the same camera. DyGLIP~\cite{quach2021dyglip} predicts links in a dynamic graph of tracklets. Tran and Vi~\cite{tran2024efficient} accumulate appearance features along local tracks and compare the resulting representations across cameras. OCMCTrack~\cite{specker2024ocmctrack} revisits local-to-global assignments using appearance and position. Other methods update global tracks from detections across cameras~\cite{niculescumizil2025mctr,zhen2026gmt}. In Cross-View SMOT, an association also determines which images the captioner may use. A fragmented trajectory can separate the only clear view of an item from the rest of the observations of its owner.

\subsection{Semantic Multi-Object Tracking}
\label{ssec:semantic-multi-object-tracking}
Li et al.~\cite{li2024beyond} introduced SMOT and BenSMOT, which pairs trajectories with descriptions and provides interaction labels and video summaries. Their model, SMOTer, links detections with BYTE~\cite{zhang2022bytetrack} and aggregates features along each track using self-attention. Grand-SMOT~\cite{liao2026generative} includes annotations for the scene and for individual pedestrians. Its accompanying model, LLMTrack, uses recent observations and a previous caption to generate the next description. Bonat et al.~\cite{bonat2026tfsmot} use vision--language models for training-free SMOT.

Grounded video descriptions and localized narratives connect words to regions in a video~\cite{zhou2019grounded,voigtlaender2023vln}. DAM~\cite{lian2025dam}, VideoRefer~\cite{yuan2025videorefer} and MotionAtlas~\cite{liu2026motionatlas} address the related problem of describing or reasoning about a specified region. OmniPT~\cite{fu2026omnipt} studies pedestrian tracking and understanding with vision--language models. A visual prompt can identify the intended person in a crowd. When several cameras record the crowd, the tracker must also determine which regions in the other views belong to that person.

Dense video object captioning requires the model to locate, track and describe objects~\cite{zhou2025densevoc,fiastre2026captionformer}. CRTrack-Cap~\cite{zhang2026crtrackcap} extends this formulation to synchronized cameras, sharing our goal of a unified description for a global trajectory. We study how to maintain that description as observations arrive, with an emphasis on the contribution of each view to a persistent semantic representation.

Language serves a different role in referring multi-object tracking~\cite{wu2023referring}. A query specifies which objects to follow, and a method such as iKUN~\cite{du2024ikun} can rank candidate tracks by their agreement with the query. CRTrack~\cite{chen2025crmot} extends target selection to synchronized views. ViewSAM~\cite{ge2026viewsam} models the variation in how a query appears across cameras. An expression such as \emph{people in dark coats} can select several tracks. Cross-View SMOT tracks all pedestrians and generates a separate description for each of them.

\section{Dataset}
\label{sec:dataset}
\subsection{Data Sources and Annotation Units}
Table~\ref{tab:benchmarks} compares the annotations available for tracking and description. Multi-camera datasets such as WILDTRACK~\cite{chavdarova2018wildtrack} and VisionTrack~\cite{fan2024gmt} record pedestrians from several viewpoints. CRTrack provides expressions for selecting targets. BenSMOT and Grand-SMOT pair text with tracks in individual videos. Our benchmark links one English description and a set of attributes to all camera-specific trajectories of the same pedestrian within a video group.

\begin{table*}[!t]
	\centering
	\caption{Comparison of multi-camera, referring and semantic tracking benchmarks}
	\label{tab:benchmarks}
	\footnotesize
	\setlength{\tabcolsep}{3pt}
	\renewcommand{\arraystretch}{1.18}
	\begin{tabular*}{\linewidth}{@{\extracolsep{\fill}}lccccccccc@{}}
		\toprule
		Dataset & Coverage & Views & Frames & Boxes & \shortstack{Moving\\camera} & \shortstack{Low\\light} & UAVs & \shortstack{Text\\descriptions} & \shortstack{Attribute\\labels} \\
		\midrule
		\href{https://arxiv.org/html/2407.01007v1\#S3.T1}{CAMPUS}      & 4 scenes  & 4   & 83K  & 490K   & \ensuremath{\times}    & \ensuremath{\times}    & 0 & \ensuremath{\times} & \ensuremath{\times} \\
		\href{https://arxiv.org/html/2407.01007v1\#S3.T1}{MvMHAT}      & 1 scene   & 3--4 & 31K  & 208K   & \ensuremath{\checkmark} & \ensuremath{\times}    & 0 & \ensuremath{\times} & \ensuremath{\times} \\
		\href{https://arxiv.org/html/2407.01007v1\#S3.T1}{WILDTRACK}   & 1 scene   & \textbf{7} & 3K & 40K & \ensuremath{\times} & \ensuremath{\times}    & 0 & \ensuremath{\times} & \ensuremath{\times} \\
		\href{https://arxiv.org/html/2407.01007v1\#S3.T1}{DIVOTrack}   & 10 scenes & 3   & 54K  & 560K   & \ensuremath{\checkmark} & \ensuremath{\times}    & 1 & \ensuremath{\times} & \ensuremath{\times} \\
		\href{https://arxiv.org/html/2407.01007v1\#S3.T1}{VisionTrack} & 15 scenes & 2   & 116K & 1,176K & \ensuremath{\checkmark} & \ensuremath{\checkmark} & \textbf{2} & \ensuremath{\times} & \ensuremath{\times} \\
		\midrule
		\href{https://arxiv.org/pdf/2412.17807\#page=2}{CRTrack}
		& 13 scenes & 3--4 & 82K & \textemdash{} & \ensuremath{\checkmark} & \ensuremath{\times} & 0--1 & 221 queries & \href{https://arxiv.org/pdf/2412.17807\#page=9}{8 attributes} \\
		\href{https://www.ecva.net/papers/eccv_2024/papers_ECCV/papers/05182.pdf\#page=6}{BenSMOT}
		& 3,292 videos & 1 & 151K & 335K & \textemdash{} & \textemdash{} & \textemdash{} & Track and video & \ensuremath{\times} \\
		\href{https://arxiv.org/pdf/2601.06550v3\#page=2}{Grand-SMOT}
		& 4,775 videos & 1 & \textbf{2.25M} & \textbf{2.85M} & \textemdash{} & \textemdash{} & \textemdash{} & Track and video & \ensuremath{\times} \\
		\midrule
		Ours & 14 scenes & 3--4 & 126K & 954K & \ensuremath{\checkmark} & \ensuremath{\times} & 0--1 & 543 ID captions & 11 fields + mask \\
		\bottomrule
	\end{tabular*}
\par\smallskip
\raggedright\footnotesize
K and M denote thousands and millions. A dash indicates an unreported entry. Camera and scale statistics for the first five datasets follow Fan et al.~\cite{fan2024gmt}. The final two columns distinguish text used to select targets from descriptions of tracked individuals and their structured attributes.
\end{table*}

We select 19 groups of synchronized videos with overlapping fields of view, bounding boxes and shared identity labels. DIVOTrack~\cite{hao2024divotrack}, collected by Zhejiang University, contributes ten scenes recorded by three moving cameras. Six groups come from the self-collected subset of MvMHAT~\cite{gan2021mvmhat} (MvMHAT-SC), with three or four wearable cameras per group. We count these six groups as one scene following the convention in Table~\ref{tab:benchmarks}. From the CAMPUS release~\cite{xu2016multiview} distributed with MvMHAT, we use Garden1, Garden2 and ParkingLot, each recorded by three or four fixed cameras.

We retain the original image resolution and store the tracking annotations in MOT format. When trimming or joining clips, we reindex frames and bounding boxes together, preserving the box coordinates and identity assignments. A global identifier is meaningful within its video group. We therefore use the pair consisting of the group and the identifier to collect the trajectories of one pedestrian. This prevents two unrelated people with the same numerical label in different groups from sharing a description.

\begin{figure*}[!t]
\centering
\includegraphics[width=\linewidth]{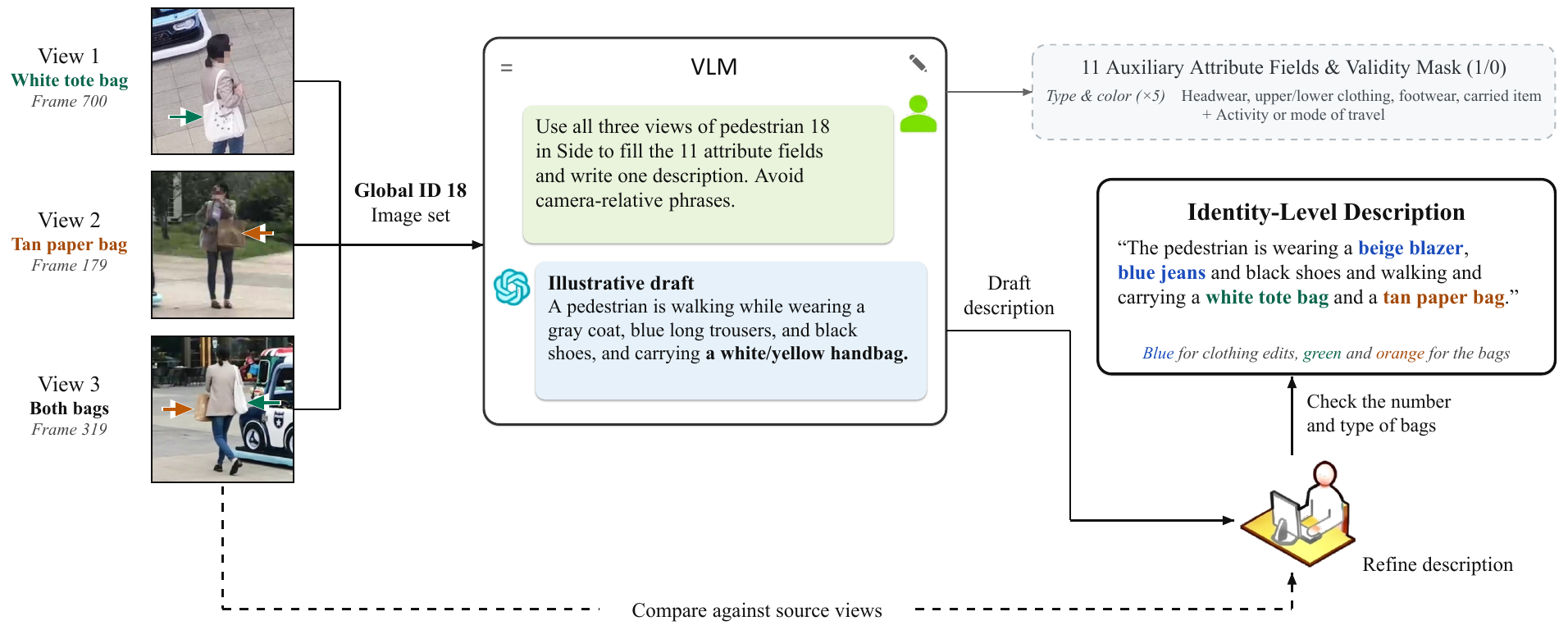}
\caption{Annotation of pedestrian~18 in Side. The crops come from different frames. Views~1 and~2 each show one bag, while View~3 shows both at once. The prompt illustrates the annotation instructions. The draft and the reviewed sentence show how annotators resolved the number and appearance of the bags.}
\label{fig:annotation}
\end{figure*}

\subsection{Cross-View Semantic Annotation}
\label{ssec:cross-view-semantic-annotation}
For each global identity, we extract pedestrian crops from the available cameras and frames. We submit the crops together in a single prompt to GPT-6, which drafts an English description and proposes values for 11 fields. Human annotators check all 543 retained records against the images. They verify the number and ownership of visible items, check when actions occur and remove details that the images do not support.

We adapt the attribute categories of CRTrack~\cite{chen2025crmot}. Five pairs of fields record the type and color of headwear, upper-body clothing, lower-body clothing, footwear and carried items. The last field records activity or mode of travel. Each field has a binary mask indicating whether its value is labeled (1) or missing (0). For example, an unlabeled item field leaves open whether the pedestrian carries an object. A camera may simply have missed the hand holding it.

Figure~\ref{fig:annotation} illustrates why the free-text description is useful alongside the fields. For pedestrian~18 in Side, the item fields give \emph{handbag} and \emph{white/yellow}. The draft treats these as a single bag. A white tote appears in View~1 and a tan paper bag in View~2. Since the images were recorded at different times, these two observations alone leave open whether the person carried both bags simultaneously. View~3 resolves the ambiguity. The reviewed sentence names both items and pairs each color with the correct bag.

Annotators also remove expressions tied to camera coordinates. A pedestrian on the left of one image may appear on the right in another. Descriptions instead refer to the person's clothes, belongings and actions. We use both main clauses and participial phrases to vary how appearance and activity are expressed.

\subsection{Dataset Statistics}
\label{ssec:dataset-statistics}
The 64 camera streams contain 125,900 frames and 953,935 boxes across 14 scenes. The 543 identities with semantic annotations account for 1,186 camera-specific trajectories. A pedestrian seen by three cameras contributes three trajectories and one description. This distinction affects how we measure the prevalence of multi-view observations.

Of the 543 identities, 197 appear in one camera, 101 in two, 193 in three and 52 in four. Thus, 346 identities (63.7\%) appear in multiple cameras. Their trajectories account for $2\times101+3\times193+4\times52=989$ of the 1,186 trajectories (83.4\%). For 336 of these 346 identities, observations from at least two cameras share a frame index. The other ten appear at disjoint times across cameras. In these cases, complementary details from two cameras can only be combined across time.

\begin{table}[!t]
\centering
\caption{Semantic annotations by split. Word types are counted separately in each column.}
\label{tab:corpus}
\renewcommand{\arraystretch}{1.19}
\begin{tabular*}{\columnwidth}{@{\extracolsep{\fill}}lrrr@{}}
\toprule
Quantity & Train & Test & Overall\\
\midrule
Video groups & 16 & 3 & 19\\
Frames across streams & 109,850 & 16,050 & 125,900\\
Identity descriptions & 467 & 76 & 543\\
Distinct descriptions & 458 & 76 & 534\\
Labeled attribute values & 3,494 & 578 & 4,072\\
Words & 8,900 & 1,796 & 10,696\\
Distinct word types & 230 & 207 & 316\\
Mean words per description & 19.1 & 23.6 & 19.7\\
\bottomrule
\end{tabular*}
\end{table}

Table~\ref{tab:corpus} summarizes the annotations. We count a field only when its mask is one. The 4,072 labeled values correspond to an average of 7.5 fields per identity. For the language statistics, we lowercase each description and count contiguous runs of letters from a to z. The 10,696 words comprise 316 distinct word types. We find 534 distinct descriptions by exact string comparison. Identical sentences remain separate annotations when they refer to different people.

\subsection{Dataset Split}
We hold out entire video groups for description generation. The training set comprises 467 identities in 16 groups. For each of eight DIVOTrack scenes, we concatenate the two original partitions in chronological order, yielding 376 descriptions across these scenes. The six full MvMHAT-SC sequences contribute 60 descriptions, and Garden1 and ParkingLot contribute 31.

The test set contains 76 annotated identities. We use the original test segments of Circle and Side, with 24 and 35 descriptions, respectively, and frames 3,001--6,000 of Garden2, with 17 descriptions. The tracking and description splits serve different purposes. Section~\ref{ssec:evaluation-protocol} specifies how each is used.

\section{Methodology}
\label{sec:methodology}

\begin{figure*}[!t]
\centering
\includegraphics[width=\textwidth]{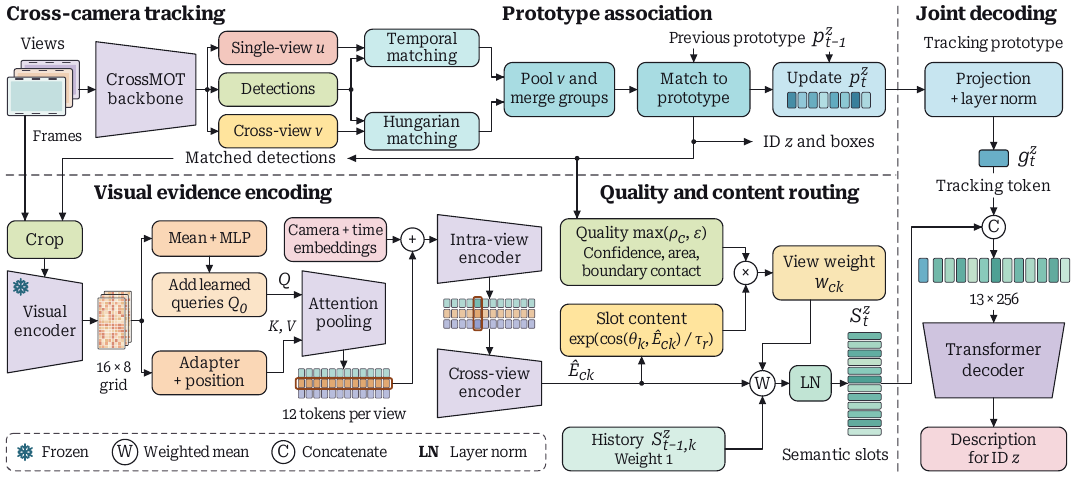}
\caption{Overview of MuSTrack. The outlined row and column show how attention operates within a view and across views, respectively. Each semantic slot weights the views by observation quality and content relevance. The decoder attends to both the tracking token and the updated semantic slots.}
\label{fig:mustrack}
\end{figure*}

As shown in Fig.~\ref{fig:mustrack}, MuSTrack generates a description for each tracked pedestrian from a tracking prototype and a semantic prototype. The tracking prototype helps determine which observations belong to the same person. Once the tracker has grouped the observations, the semantic branch determines how much each should contribute to the description. The two branches share an identity index, but their representations summarize different properties of the images.

\subsection{Problem Definition}
\label{ssec:problem-definition}

Given synchronized videos from $C$ cameras, we track each pedestrian across views and generate one description per global identity. At frame $t$, the output is
\begin{equation}
	\mathcal Y_t=\left\{\left(z,\mathcal B_t^z,\hat y_t^z\right)\right\}_{z\in\mathcal Z_t},
\end{equation}
where $\mathcal Z_t$ contains the tracked identities, $\mathcal B_t^z$ the bounding boxes of $z$ across views, and $\hat y_t^z$ its latest natural-language description. Specifically,
\begin{equation}
\mathcal B_t^z=\{(c,b_t^{z,c})\mid c\in\mathcal C_t^z\},
\end{equation}
where $\mathcal C_t^z$ denotes the cameras in which $z$ is tracked at time $t$, and $b_t^{z,c}\in\mathbb R^4$ is its predicted bounding box in camera $c$. 

The camera index appears in the set of boxes because the coordinates refer to a particular image. The description carries only the identity and time indices. For example, if a person exits the first of two cameras, the set of boxes loses one entry. Details observed by the first camera can still inform the description in the second. Conversely, a newly visible object can change the description without changing the global identity.

\subsection{Cross-Camera Tracking Backbone}
\label{ssec:cross-camera-tracking-backbone}

Our tracking backbone follows the dual-embedding design of CrossMOT~\cite{hao2024divotrack}. For each detection $d$ in camera $c$ at time $t$, the model predicts a bounding box, while the single-view matching branch and cross-view matching branch extract L2-normalized identity embeddings $u_t^{c,d},v_t^{c,d}\in\mathbb R^{512}$, respectively. The single-view embedding $u_t^{c,d}$ supports temporal association within each camera using the DeepSORT association scheme~\cite{wojke2017deepsort}, which combines motion-gated appearance matching with IoU matching. The cross-view embedding $v_t^{c,d}$ supports similarity-based Hungarian matching between detections in synchronized views. These cross-view correspondences propagate identities across cameras and provide the initial tracking results.

To reduce identity fragmentation after temporal matching failures, we aggregate cross-view embeddings across cameras and time into persistent tracking prototypes. We first compare observation groups formed by CrossMOT within the current frame. We then match the resulting groups to identities accumulated over earlier frames.

At time $t$, detections assigned the same identity by CrossMOT form an observation group $i$. Let $\mathcal D_t^i$ contain the camera--detection index pairs $(c,d)$ of these detections. Its pooled representation is
\begin{equation}
	q_t^i=\operatorname{Norm}\!\left(\sum\nolimits_{(c,d)\in\mathcal D_t^i}v_t^{c,d}\right),
\end{equation}
where $\operatorname{Norm}$ denotes L2 normalization. We merge groups only if the cosine similarity of their pooled representations exceeds a threshold and the merged group contains at most one observation per camera. For each resulting group $j$, let $\mathcal G_t^j$ contain the indices of its constituent observation groups. Its representation is
\begin{equation}
	q_t^j=\operatorname{Norm}\!\left(\sum\nolimits_{i\in\mathcal G_t^j}q_t^i\right).
\end{equation}

The camera constraint rules out a merge when both groups already contain a detection in the same image. For instance, two pedestrians wearing similar coats may yield a high cosine similarity. Seeing both at once in a camera provides a direct reason to keep their tracks separate. The normalization within each group gives each group one unit vector in the second sum even if the groups contain different numbers of detections.

We then compare these groups with historical identities. For each previously observed identity $z$, we pool the embeddings of all its detections before time $t$ to obtain
\begin{equation}
	p_{t-1}^z=\operatorname{Norm}\!\left(
	\sum\nolimits_{\tau<t}\sum\nolimits_{(c,d)\in\mathcal D_\tau^z}v_\tau^{c,d}
	\right),
\end{equation}
where $\mathcal D_\tau^z$ contains the valid detections assigned to identity $z$ at time $\tau$. Prototypes persist across tracking interruptions to enable identity recovery. Groups inherit matched identities based on the highest cosine similarities. Unmatched groups receive provisional IDs. We update each prototype with the assigned embeddings.

We rematch these provisional IDs to historical prototypes using accumulated embeddings. Reassignment requires consistent matches across updates and no simultaneous observations in the same camera.

This second opportunity to match a person is useful when the first crop after an interruption contains only a partial view. As additional detections arrive, their embeddings contribute to the provisional representation. The tracker can then compare a set of observations with the earlier prototype. The historical prototype pools individual detection embeddings, whereas the within-frame merge pools normalized group representations.

\subsection{Cross-View Description Generation}
\label{ssec:cross-view-description-generation}

The semantic branch encodes individual crops, exchanges information across views, updates a persistent memory and decodes a sentence. We use Transformer layers~\cite{vaswani2017attention} for the two encoding steps following spatial pooling and for the language decoder.

\subsubsection{Visual Evidence Encoding}
\label{ssec:visual-evidence-encoding}

At time $t$, let ${\mathcal O_t^z}$ denote the cameras with a matched detection of identity $z$. For each $c\in{\mathcal O_t^z}$, we extract the crop from the original image using $b_t^{z,c}$. We project convolutional crop features to $D$ channels and bilinearly sample $N$ locations on a regular grid to obtain $R_t^{z,c}\in\mathbb R^{N\times D}$, with row $R_{t,n}^{z,c}$ representing location $n$.
\begin{equation}
	R_t^{z,c}=\operatorname{Bilinear}\!\left(
	\operatorname{Conv}_{1\times1}(\operatorname{ReLU}(\operatorname{Conv}_{3\times3}(F_t^{z,c})))
	\right),
\end{equation}
where $F_t^{z,c}$ is the backbone feature map for the crop, $\operatorname{Conv}$ denotes convolution with the specified kernel and $\operatorname{Bilinear}$ denotes bilinear sampling.

The sampled features $R_t^{z,c}$ feed two complementary paths. The first averages across locations to obtain the global crop descriptor
\begin{equation}
	r_t^{z,c}=\operatorname{Norm}\!\left(\frac{1}{N}\sum\nolimits_{n=1}^{N}R_{t,n}^{z,c}\right),
\end{equation}
where $r_t^{z,c}\in\mathbb R^D$. The second path applies a shared residual adapter to each $R_{t,n}^{z,c}$. A linear projection to $d$ dimensions and a nonlinear bottleneck give
\begin{multline}
	\operatorname{Adapter}(R_{t,n}^{z,c})=\operatorname{LN}\!\big[W_p(R_{t,n}^{z,c})\\
	+W_2(\operatorname{Dropout}(\operatorname{GELU}(W_1(R_{t,n}^{z,c}))))\big],
\end{multline}
where $W_p:\mathbb R^D\!\to\!\mathbb R^d$ is a learned linear projection, $W_1$ and $W_2$ are learned affine maps forming the bottleneck, and $\operatorname{LN}$ denotes layer normalization. We apply this transformation to all rows of $R_t^{z,c}$ and add two-dimensional sinusoidal position encodings to obtain
\begin{equation}
	\widetilde r_t^{z,c}=\operatorname{Adapter}(R_t^{z,c})+P,
\end{equation}
where $P\in\mathbb R^{N\times d}$ contains the positional encodings and $\operatorname{Adapter}$ acts independently on each row. The descriptor $r_t^{z,c}$ supplies whole-crop context for query conditioning, while $\widetilde r_t^{z,c}\in\mathbb R^{N\times d}$ retains location-specific vectors for attention pooling.

We use the descriptor to shift a shared set of pooling queries according to the content of the crop, giving
\begin{equation}
	Q_t^{z,c}=Q_0+\operatorname{MLP}(r_t^{z,c}),
\end{equation}
where $Q_0\in\mathbb R^{M\times d}$ contains $M$ learned queries and $\operatorname{MLP}$ projects the descriptor to an $M\times d$ matrix. The location-specific features supply both keys and values, so
\begin{equation}
	K_t^{z,c}=V_t^{z,c}=\widetilde r_t^{z,c}.
\end{equation}
Attention pooling then gives
\begin{equation}
	E_t^{z,c}=\operatorname{LN}\!\left[
	\operatorname{Attn}(Q_t^{z,c},K_t^{z,c},V_t^{z,c})+Q_t^{z,c}
	\right],
\end{equation}
where $\operatorname{Attn}$ denotes scaled dot-product attention over the $N$ spatial locations. Each view yields $M$ visual tokens $E_t^{z,c}\in\mathbb R^{M\times d}$.

The rows of $Q_0$ give the slots a common ordering across crops. Conditioning on the crop lets a given query attend to different spatial locations as the viewpoint changes. A bag on the left of a frontal crop can lie on the right of a rear crop. Pooling before cross-view attention lets both crops contribute to the same slot without requiring their image coordinates to coincide. The slots are learned from the description objective and have no prescribed correspondence to the 11 annotation fields.

\begin{figure}[!t]
\centering
\includegraphics[width=\columnwidth]{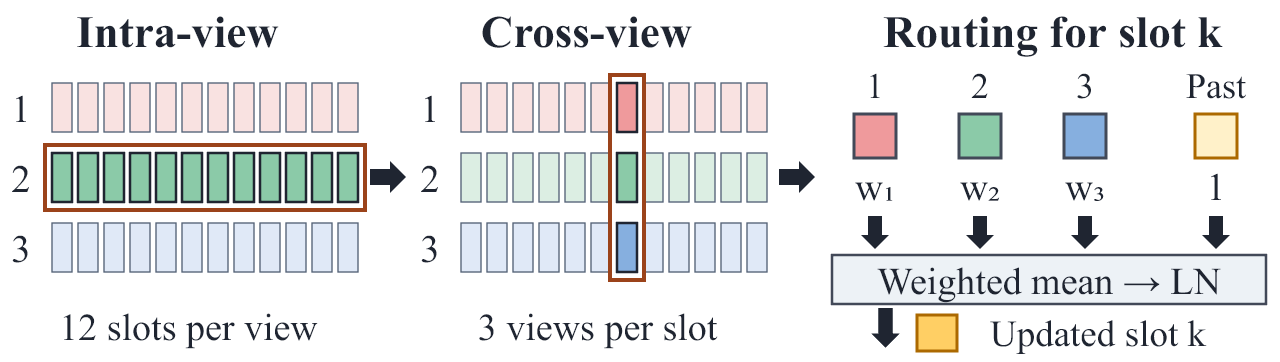}
\caption{Attention operates within each view (row) and across views for each slot (column). For slot $k$, $w_c=w_{t,k}^{z,c}$ combines view quality and content relevance. The previous slot has unit weight after the first update.}
\label{fig:fusion-routing}
\end{figure}

\subsubsection{Cross-View Fusion}
\label{ssec:cross-view-fusion}

We add learned camera and time embeddings $e_c,e_t\in\mathbb R^d$ to each crop's $M$ tokens and apply the local Transformer encoder to obtain
\begin{equation}
	\bar E_t^{z,c}=\operatorname{Enc}_{\mathrm{local}}(E_t^{z,c}+e_c+e_t),
\end{equation}
where $\bar E_t^{z,c}\in\mathbb R^{M\times d}$. Each crop is processed independently, so attention relates only the tokens within that crop.

Let $\bar E_t^z$ collect the locally encoded sequences for $z$ across cameras $c\in\mathcal O_t^z$. The cross-view Transformer encoder jointly processes tokens occupying the same slot across cameras. Applying this operation independently to all $M$ slots gives
\begin{equation}
	\widehat E_t^z=\operatorname{Enc}_{\mathrm{view}}(\bar E_t^z).
\end{equation}
Each camera $c$ yields $M$ tokens, with $\widehat E_{t,k}^{z,c}\in\mathbb R^d$ at slot $k$. Both encoders use multi-head self-attention and feed-forward layers with residual connections and layer normalization. The resulting tokens combine within-crop context with information from other views (Fig.~\ref{fig:fusion-routing}).

For example, three cameras and twelve slots give a $3\times12$ array of tokens for one person. Local attention operates on three sequences of length twelve. Cross-view attention then operates on twelve sequences of length three, each with one token from every available camera. The output still contains a separate token for every view and slot. Keeping that dimension allows the routing step to distinguish the contributions of the individual cameras.

\subsubsection{Quality and Content Routing}
\label{ssec:quality-and-content-routing}

We maintain a semantic memory $S_t^z\in\mathbb R^{M\times d}$ for each identity, combining current cross-view evidence with historical information. We compute observation quality $\rho_t^{z,c}\in[0,1]$ by multiplying detection confidence by factors for relative box area and image boundary contact, to reduce the contribution of unreliable observations.

For each slot $k$, a learned scoring vector $\theta_k\in\mathbb R^d$ scores the token from each camera to determine its contribution to the memory update together with observation quality. The resulting weight is
\begin{equation}
	w_{t,k}^{z,c}=\max(\rho_t^{z,c},\epsilon)
	\exp\!\left(
	\frac{\operatorname{Norm}(\theta_k)^\top\operatorname{Norm}(\widehat E_{t,k}^{z,c})}{\tau_r}
	\right),
\end{equation}
where $\tau_r>0$ is a fixed temperature and $\epsilon>0$ is a small constant for numerical stability. Scores are computed separately for each slot, allowing different slots to emphasize different cameras.

We assign the historical state a weight of $1$ and jointly normalize it with the current-view weights to obtain $\alpha_{t,k}^{z,\mathrm{hist}}$ and $\alpha_{t,k}^{z,c}$, respectively. To make this normalization explicit, let $h$ be zero on the first update for $z$ and one on later updates. For a nonempty set of observations, the denominator and coefficients are
\begin{equation}
\begin{aligned}
Z_{t,k}^{z} &=h+\sum_{c\in\mathcal O_t^z} w_{t,k}^{z,c},\\
\alpha_{t,k}^{z,\mathrm{hist}} &= h/Z_{t,k}^{z}, \qquad
\alpha_{t,k}^{z,c}=w_{t,k}^{z,c}/Z_{t,k}^{z}.
\end{aligned}
\label{eq:normalize}
\end{equation}
The memory update is
\begin{equation}
	S_{t,k}^z=\operatorname{LN}\!\left(
	\alpha_{t,k}^{z,\mathrm{hist}}S_{t-1,k}^z
	+\sum\nolimits_{c\in\mathcal O_t^z}\alpha_{t,k}^{z,c}\widehat E_{t,k}^{z,c}
	\right).
\end{equation}
The historical term retains information accumulated from previous observations. We initialize $S_0^z$ to zero and retain the memory when no fresh detection is available.

Equation~\eqref{eq:normalize} distinguishes two effects of routing. Within a slot, two views with equal content scores contribute in proportion to their quality factors after applying the lower bound $\epsilon$. Across slots, the same pair of views can change order because each slot has its own scoring vector. The sum of the current weights also determines how much history survives before layer normalization. If these weights sum to one on a later update, the previous state and the combined current observations each receive half the weight. With only a single crop on the first update, its normalized weight is one for every slot.

\subsubsection{Description Decoding}
\label{ssec:description-decoding}

After association, we map the updated tracking prototype $p_t^z\in\mathbb R^{512}$ to $g_t^z\in\mathbb R^d$ by a learned affine projection and layer normalization, then concatenate $g_t^z$ with semantic memory $S_t^z$ to form the decoder input
\begin{equation}
	H_t^z=[g_t^z;S_t^z]\in\mathbb R^{(M+1)\times d}.
\end{equation}
The tracking prototype supplies identity-discriminative features accumulated across cameras and time, while the semantic memory encodes complementary semantic information for describing the person.

An autoregressive Transformer decoder jointly attends to both components of $H_t^z$. Given the reference description $y^z=(y_1^z,\ldots,y_{L^z}^z)$, we minimize the token-level cross-entropy
\begin{equation}
	\mathcal L_{\mathrm{desc}}=-\sum\nolimits_{j=1}^{L^z}\log P(y_j^z\mid y_{<j}^z,H_t^z),
\end{equation}
where $L^z$ is the description length and $y_{<j}^z$ denotes the reference prefix preceding position $j$. 

At each decoding step the model can attend to a different combination of the $M+1$ tokens. The historical observations enter through these tokens, so the length of the visual input to the decoder stays fixed as the trajectory grows. During training, the decoder receives the reference prefix. At inference, it starts from a beginning-of-sequence token and extends its own prefix greedily until it emits the end token or reaches the length limit.

\section{Experiments}
\label{sec:experiments}
We evaluate how reliably the tracker associates pedestrians across cameras and how well the resulting descriptions agree with the human-reviewed references. We first compare tracking methods, then vary the tracker and captioner to examine their contributions to description quality. We then examine the effects of camera coverage, memory size, fusion weights and the global identity token.

\subsection{Experimental Setup}
\label{ssec:experimental-setup}
\subsubsection{Evaluation Protocol}
\label{ssec:evaluation-protocol}
For tracking, we follow the official DIVOTrack split. For each MvMHAT and CAMPUS sequence, we train on the first half and evaluate on the second half. This protocol evaluates temporal segments from all 19 video groups. We compute a score for each group and take the unweighted mean. For a tracking metric $s$, the reported percentage is
\begin{equation}
\overline{s}=\frac{100}{19}\sum_{g=1}^{19}s_g,
\end{equation}
where $s_g$ is the score for group $g$ expressed as a fraction. A short sequence and a long sequence thus have the same influence on the final score, even if their numbers of boxes differ substantially.

For description generation, we use the 16 training groups in Table~\ref{tab:corpus} and evaluate on Circle, Side and Garden2. The split holds out these three groups from semantic training. The distinction between the two protocols matters for interpreting a result on Garden2, for example. The tracker can use the first half for training, whereas the captioner sees no Garden2 descriptions during training. Consequently, the two sets of scores summarize different video populations.

We associate predicted trajectories with annotated identities by spatiotemporal overlap. The association determines which reference sentence to use for a predicted track. Several cameras can contribute images to that track, but the reference remains a single sentence. A person visible in all three cameras therefore provides one reference, just as a person observed in only one camera does.

The three test groups contain 76 annotated identities. This count describes the available references. When empty predictions are excluded, the set of scored identities can differ between methods. We report the language scores for the available descriptions and treat coverage and sentence quality as distinct aspects of the task. The reference review also drew on model predictions during calibration. Comparisons against these references should therefore be interpreted as diagnostic measurements on this benchmark.

\subsubsection{Tracking Metrics}
Following DIVOTrack~\cite{hao2024divotrack}, we report cross-view matching accuracy (CVMA) and cross-view identity F1 (CVIDF1). CVMA penalizes missed observations, false positives and inconsistent matches. Let $m_t$, $f_t$, $e_t$ and $n_t$ be the numbers of misses, false positives, mismatched pairs and annotated objects across views at frame $t$, respectively. The score for a group is
\begin{equation}
\mathrm{CVMA}=1-\frac{\sum_t(m_t+f_t+2e_t)}{\sum_t n_t}.
\end{equation}
A mismatched pair contributes twice to the numerator. CVIDF1 combines cross-view matching precision $P$ and recall $R$ through their harmonic mean,
\begin{equation}
\mathrm{CVIDF1}=\frac{2PR}{P+R}.
\end{equation}
The first metric relates errors to the total number of annotated objects. The second asks how well the predicted matches cover the true correspondences and how often the proposed matches are correct. Changes in the two percentages need not be of the same magnitude.

\subsubsection{Description Metrics}
We use four measures of agreement with the reference text. BLEU-4~\cite{papineni2002bleu} combines modified $n$-gram precisions through order four with a brevity penalty. It rewards agreement on short phrases, including combinations of an item and its modifiers. METEOR~\cite{banerjee2005meteor} aligns words in the two sentences, taking account of precision, recall and fragmentation. ROUGE-L~\cite{lin2004rouge} uses the longest common subsequence, allowing gaps between words that occur in the same order. CIDEr~\cite{vedantam2015cider} compares weighted $n$-gram representations, giving less weight to phrases that recur across many references.

These distinctions matter for descriptions that share a common sentence structure. For instance, adding a color between an article and a noun can break a contiguous match while preserving the order of the shared words. A frequently repeated phrase about walking can contribute to word overlap even when the description omits an unusual item. We therefore compare each metric across systems on its own scale. We retain the original decimal scores for language and use percentage points for differences in tracking accuracy and identity F1.

\subsubsection{Tracking Implementation}
\label{ssec:implementation-details}
We initialize the tracker from the released CrossMOT weights and fine-tune the DLA-34 backbone~\cite{yu2018dla} and tracking network on MvMHAT and CAMPUS. The CrossMOT baseline and our tracker use the same fine-tuned detector and embedding weights. Their comparison changes the association procedure while keeping the learned detection and appearance features fixed.

Historical prototype matching uses a cosine similarity threshold of 0.825 and a minimum margin of 0.02 between the two best scores. The threshold tests the absolute strength of a candidate. The margin tests whether a second identity provides an almost equally good explanation for the observation. An unmatched group can accumulate further evidence under a provisional identity. Reassociation requires at least three valid observations and two consecutive matches to the same historical identity, subject to the camera conflict constraint.

For mature local tracks, Kalman predictions can bridge gaps of up to two missing frames. A predicted box can keep a location in the tracking output even when the detector misses the pedestrian. Only a matched detection supplies a fresh crop for the semantic branch. If another camera still detects the person, that camera can update the memory. If none does, the previous memory is retained.

\subsubsection{Description Implementation}
MuSTrack samples up to three frames per view and at most 12 observations per identity. Each observation comes from one camera at one time. Thus three views can supply up to nine crops, while four views can reach the overall limit of twelve. An identity observed briefly or in only one view may supply fewer crops. These bounds describe the sampled inputs for description evaluation, independently of the number of boxes in the full tracking output.

We resize each pedestrian crop to $320\times576$ pixels. The frozen visual encoder supplies a $16\times8$ grid of features with $D=512$ channels. Attention pools these $N=128$ spatial vectors into $M=12$ tokens of width $d=256$ by default. The local and cross-view encoders each contain one Transformer layer. The two-layer decoder receives 12 semantic tokens and one projected tracking token. The encoders and decoder use eight attention heads, a feed-forward width of 768 and dropout of 0.1.

We train the semantic branch in two stages. The first 12 epochs use ground-truth trajectories, so all observations in a training example share the annotated identity. For the next eight epochs, we use fixed predicted tracks. These inputs expose the captioner to the crop boundaries and gaps produced by the tracker. Freezing the visual encoder and fixing the predicted trajectories allow the semantic modules to adapt to this input distribution without changing the associations during training.

Both stages use AdamW~\cite{loshchilov2019adamw} with a learning rate of $5\times10^{-5}$, weight decay of $10^{-4}$ and a batch size of one. We clip the gradient norm at 5 and select checkpoints using held-out identities from the training scenes. At inference, the decoder selects the highest-probability token at each step, with a limit of 64 text tokens per description. This length limit controls the generated sentence independently of the number of visual tokens.

\subsection{Cross-View Tracking Results}
\label{ssec:main-results}
\label{ssec:cross-view-tracking-results}
We compare our tracker with MvMHAT, CrossMOT and five person re-identification methods in Table~\ref{tab:tracking}. Among the re-identification baselines, MGN has the highest CVMA and CVIDF1. The order of the other methods depends on the metric. StrongReID scores above OSNet on CVMA, for example, while OSNet has the higher CVIDF1.

\begin{table}[!t]
\caption{Cross-view tracking on 19 video groups. Both metrics are macro-averaged percentages.}
\label{tab:tracking}
\centering
\small
\setlength{\tabcolsep}{2pt}
\renewcommand{\arraystretch}{1.17}
\begin{tabular*}{\columnwidth}{@{\extracolsep{\fill}}lrr@{}}
\toprule
Method & CVMA $\uparrow$ & CVIDF1 $\uparrow$\\
\midrule
MGN~\cite{wang2018mgn} & 62.81 & 60.10\\
StrongReID~\cite{luo2020strong} & 61.78 & 58.53\\
OSNet~\cite{zhou2019osnet} & 61.15 & 59.01\\
CT~\cite{wieczorek2021centroids} & 60.23 & 58.12\\
AGW~\cite{ye2022reid} & 54.96 & 54.72\\
MvMHAT~\cite{gan2021mvmhat} & 14.96 & 29.22\\
CrossMOT~\cite{hao2024divotrack} & 70.01 & 66.22\\
Ours & \textbf{70.36} & \textbf{69.45}\\
\bottomrule
\end{tabular*}
\end{table}

CrossMOT improves over MGN on both measures, reaching 70.01\% CVMA and 66.22\% CVIDF1. MuSTrack achieves the highest scores in the table, with 70.36\% CVMA and 69.45\% CVIDF1. Relative to CrossMOT, the gains are 0.35 and 3.23 percentage points, respectively. The larger change in identity F1 is consistent with the role of the persistent tracking prototype in reconnecting observations across interruptions.

Consider a local track that ends as a pedestrian passes behind an obstacle. On reappearance, the local tracker may assign a new identifier even if detections on either side of the obstacle are accurate. Recovering the historical identity changes which observations belong together without requiring more detections in the visible frames. This example illustrates why a change in association can have a larger effect on identity matching than on the aggregate error rate. The table measures the combined effect of the association changes, including group merging and reassociation.

For description generation, the relevant consequence is the set of crops that remains available after an interruption. Suppose the pedestrian turns just before disappearing, revealing an item that is hidden after reappearance. If the tracker starts a new global identity, the later track has no access to that observation. Recovering the earlier identity lets the captioner retain the corresponding semantic state. We next examine whether the change in tracking input is reflected in the description scores.

\subsection{Identity-Level Description Results}
\label{ssec:identity-level-description-results}
Table~\ref{tab:descriptions} lists the tracking source and the captioner separately. This distinction is important because a difference between two complete systems can arise either from the observations assigned to a person or from the way those observations are described.

\begin{table*}[!t]
\caption{Identity-level description scores on Circle, Side and Garden2. The first two columns specify the source of the trajectories and the model that generates the description.}
\label{tab:descriptions}
\centering
\small
\setlength{\tabcolsep}{2pt}
\renewcommand{\arraystretch}{1.17}
\begin{tabular*}{\textwidth}{@{\extracolsep{\fill}}llrrrr@{}}
\toprule
Tracking and association & Captioner & BLEU-4 $\uparrow$ & METEOR $\uparrow$ & ROUGE-L $\uparrow$ & CIDEr $\uparrow$\\
\midrule
Ours & DAM & 0.0426 & 0.2045 & 0.2626 & 0.0149\\
Ours & VideoRefer & 0.0564 & 0.1448 & 0.3007 & 0.1023\\
CrossMOT & MuSTrack & 0.1494 & 0.2107 & 0.3233 & 0.3081\\
CaptionFormer + cross-camera association & CaptionFormer & 0.1164 & 0.2068 & 0.3175 & 0.2450\\
SMOTer + cross-camera association & SMOTer & 0.1191 & 0.2066 & 0.3098 & 0.2468\\
Ours & MuSTrack & \textbf{0.1526} & \textbf{0.2200} & \textbf{0.3340} & \textbf{0.3269}\\
\bottomrule
\end{tabular*}
\end{table*}

\subsubsection{Captioners Using the Same Tracker}
We apply DAM~\cite{lian2025dam} and VideoRefer~\cite{yuan2025videorefer} with their released weights to the tracks produced by our association method. VideoRefer scores higher than DAM on BLEU-4, ROUGE-L and CIDEr, whereas DAM achieves a higher METEOR score. Neither has the benefit of the two-stage training on our pedestrian descriptions.

With the same tracking source, MuSTrack achieves 0.1526 BLEU-4, 0.2200 METEOR, 0.3340 ROUGE-L and 0.3269 CIDEr. These are the highest scores across the six configurations. The comparison with the released models reflects both the captioning architecture and adaptation to the vocabulary and phrasing of our benchmark. We examine models trained on the same data to put these differences in context.

\subsubsection{Captioners Trained on the Benchmark}
We train CaptionFormer~\cite{fiastre2026captionformer} and SMOTer~\cite{li2024beyond} on our data and extend each with cross-camera association. This step links camera-specific observations before evaluating a description against the corresponding global identity. The two adaptations yield close METEOR scores of 0.2068 and 0.2066. SMOTer attains the higher BLEU-4 and CIDEr, while CaptionFormer attains the higher ROUGE-L.

To assess how much the comparison depends on our association procedure, we also run the MuSTrack captioner on CrossMOT trajectories. Under this condition, CIDEr reaches 0.3081, compared with 0.2450 for CaptionFormer and 0.2468 for SMOTer. The CrossMOT pairing also scores above both adaptations on BLEU-4, METEOR and ROUGE-L. Thus, the ordering of these systems persists even when MuSTrack receives trajectories produced without our prototype-based reassociation. The adapted systems have their own tracking inputs, so the size of this difference describes the systems as evaluated.

\subsubsection{Effect of the Tracking Input}
Keeping the MuSTrack captioner fixed gives a more direct comparison of the two tracking inputs. Replacing CrossMOT trajectories with ours increases BLEU-4 from 0.1494 to 0.1526, METEOR from 0.2107 to 0.2200 and ROUGE-L from 0.3233 to 0.3340. The absolute changes are 0.0032, 0.0093 and 0.0107, respectively. CIDEr rises by 0.0188, or 6.1\% relative to 0.3081.

The tracker supplies two inputs to the decoder through different paths. Its assignments determine which crops contribute to the semantic memory, and its accumulated appearance features supply the projected tracking token. Recovering an identity can change both inputs even when the captioner's parameters stay fixed. The increase across all four scores describes their joint effect. The tracking scores in Table~\ref{tab:tracking} average over a broader set of sequences, so the 3.23-point increase in CVIDF1 cannot be translated directly into an expected change in CIDEr.

\subsection{Ablation Studies}
\label{ssec:ablation-studies}
We first vary the camera inputs and the number of semantic slots. We then examine the routing weights and decoder inputs of the three-view model with 12 slots.
\subsubsection{Cross-View Observations}
\label{ssec:cross-view-observations}
We restrict the input to one camera at a time and compare the resulting descriptions with those generated from all three cameras. Table~\ref{tab:views} shows that no individual camera leads on every metric. Camera~1 has the highest single-view BLEU-4 and CIDEr, Camera~2 the highest METEOR and Camera~3 the highest ROUGE-L. We therefore compare the three-view configuration with the strongest individual camera separately for each metric.

\begin{table}[!t]
\caption{Description scores with one camera and with all three cameras.}
\label{tab:views}
\centering
\small
\setlength{\tabcolsep}{2pt}
\renewcommand{\arraystretch}{1.17}
\begin{tabular*}{\columnwidth}{@{\extracolsep{\fill}}lrrrr@{}}
\toprule
Input & BLEU-4 $\uparrow$ & METEOR $\uparrow$ & ROUGE-L $\uparrow$ & CIDEr $\uparrow$\\
\midrule
Camera 1 & 0.1243 & 0.1967 & 0.3150 & 0.2984\\
Camera 2 & 0.1144 & 0.2098 & 0.2788 & 0.2967\\
Camera 3 & 0.1213 & 0.1880 & 0.3173 & 0.2822\\
Three views & \textbf{0.1526} & \textbf{0.2200} & \textbf{0.3340} & \textbf{0.3269}\\
\bottomrule
\end{tabular*}
\end{table}

With three views, BLEU-4 rises from 0.1243 to 0.1526, a gain of 0.0283 over Camera~1. METEOR improves by 0.0102 over Camera~2, and ROUGE-L improves by 0.0167 over Camera~3. This comparison allows the choice of single camera to vary across metrics, yet the same three-view configuration exceeds all three single-view maxima.

The CIDEr scores provide a useful measure of the size of this effect. The difference between the strongest and weakest single views is $0.2984-0.2822=0.0162$. Combining the cameras raises CIDEr from 0.2984 to 0.3269, a gain of 0.0285, or 9.6\%. The gain from adding views therefore exceeds the entire range obtained by changing which single camera supplies the observations.

A second camera can reveal details hidden from the first and keep a pedestrian in view for longer. Even when the cameras never capture the person simultaneously, the persistent identity can connect the observations. In this case temporal accumulation is essential, since cross-view attention at any one frame has only a single view of the person.

These two sources of information vary together in the camera comparison. The sampling limit applies separately to each view, so the three-view model can also receive more crops per identity. The comparison measures the combined benefit of viewpoint diversity and observation coverage under this sampling rule. The single-view rankings alone do not establish which camera best reveals a particular attribute.

\subsubsection{Number of Semantic Memory Slots}
\label{ssec:number-of-semantic-memory-slots}
We vary $M$ from 10 to 14 while keeping the tracking results, frozen visual encoder and training schedule fixed. Each additional slot introduces one more pooling query per crop, a corresponding position for exchanging information across views and one more memory token for the decoder. The projected tracking token is present in every configuration and is excluded from $M$.

\begin{table}[!t]
\caption{Description scores as the number of semantic slots varies. The decoder receives one additional tracking token.}
\label{tab:slots}
\centering
\small
\setlength{\tabcolsep}{2pt}
\renewcommand{\arraystretch}{1.17}
\begin{tabular*}{\columnwidth}{@{\extracolsep{\fill}}crrrr@{}}
\toprule
$M$ & BLEU-4 $\uparrow$ & METEOR $\uparrow$ & ROUGE-L $\uparrow$ & CIDEr $\uparrow$\\
\midrule
10 & 0.1320 & 0.2140 & \textbf{0.3347} & 0.2699\\
11 & 0.1212 & 0.2132 & 0.3261 & 0.2471\\
\textbf{12} & \textbf{0.1526} & 0.2200 & 0.3340 & \textbf{0.3269}\\
13 & 0.1407 & \textbf{0.2209} & 0.3321 & 0.3016\\
14 & 0.1194 & 0.2137 & 0.3269 & 0.3120\\
\bottomrule
\end{tabular*}
\end{table}

\begin{table}[!t]
\caption{Inference-time ablation of fusion weights and the global identity token. Check marks indicate enabled components. Bold denotes the best score at the displayed precision.}
\label{tab:routing-identity}
\centering
\small
\setlength{\tabcolsep}{2pt}
\renewcommand{\arraystretch}{1.17}
\begin{tabular*}{\columnwidth}{@{\extracolsep{\fill}}lcccrrrr@{}}
\toprule
 Quality & Content & Global identity token & BLEU-4 $\uparrow$  & CIDEr $\uparrow$\\
\midrule
 \textemdash & \textemdash & $\checkmark$ & 0.138  & 0.284\\
 $\checkmark$ & \textemdash & $\checkmark$ & 0.152  & 0.323\\

 \textemdash & $\checkmark$ & $\checkmark$ & 0.137 & 0.285\\
 $\checkmark$ & $\checkmark$ & \textemdash & 0.063 & 0.138\\
\midrule
 $\checkmark$ & $\checkmark$ & $\checkmark$ & \textbf{0.153}  & \textbf{0.327}\\
\bottomrule
\end{tabular*}
\end{table}

Table~\ref{tab:slots} shows that the scores vary nonmonotonically with the number of slots. Increasing $M$ from 10 to 11 reduces all four scores. Increasing it from 11 to 12 improves all four, with BLEU-4 reaching 0.1526 and CIDEr reaching 0.3269. These are the highest values of the two metrics in the tested range. ROUGE-L at $M=12$ is 0.0007 below its maximum at $M=10$.

The move from 12 to 13 slots illustrates the trade-off between metrics. METEOR reaches its maximum of 0.2209, an increase of 0.0009. At the same time, BLEU-4 falls by 0.0119 and CIDEr by 0.0253. At 14 slots, CIDEr recovers to 0.3120, but all four scores remain below those at 12 slots. We therefore use 12 semantic slots and one tracking token in the main experiments.

The slot count has a different interpretation from the number of cameras. Adding a camera can supply a previously unseen observation. Adding a slot changes how the model represents the observations it already has. In particular, the slots can attend to overlapping regions of a crop, and a single phrase may draw on several slots. The performance at $M=12$ gives an empirical choice for this architecture and training schedule. It does not imply a one-to-one mapping between the slots and the annotated fields.

\subsubsection{Fusion Weights and the Global Identity Token}
\label{ssec:routing-identity}
We examine how the trained captioner uses the two routing factors and the global identity token. In Table~\ref{tab:routing-identity}, all five configurations use the same checkpoint, predicted tracks, sampled observations and greedy decoding procedure. We change only the indicated components at inference and score the same 75 matched identities across Circle, Side and Garden2. We do not retrain the model for individual configurations.

The Quality and Content columns refer to the two factors in the view weight $w_{t,k}^{z,c}$. Average fusion assigns unit weight to every current view and to the previous slot when available. Quality only retains the crop quality factor, so all slots share the same view weights. Content only uses the learned score for each slot. All three variants retain the visual encoders and normalize the weights as in~\eqref{eq:normalize}.

Quality weighting accounts for most of the gain over average fusion. It raises BLEU-4 from 0.138 to 0.152 and CIDEr from 0.284 to 0.323. Content weighting alone yields scores close to those of average fusion. Adding content weighting to quality weighting raises CIDEr further to 0.327, with smaller gains in BLEU-4 and METEOR. Quality only and the full model both reach 0.334 ROUGE-L at the precision shown. Thus, for this checkpoint, the clearest benefit of slot-specific content scores appears when the model also accounts for crop quality.

To isolate the global identity token, we keep both routing factors active and remove only the first token from the decoder input. All 12 semantic slots remain available. This experiment uses the standalone captioner, which builds the identity prototype from the sampled crops in the semantic branch. The integrated model in Section~\ref{ssec:description-decoding} receives its prototype directly from the tracker. In the standalone evaluation, all five configurations compute the same prototype and retain the same track assignments.

Without the identity token, BLEU-4 falls from 0.153 to 0.063 and CIDEr from 0.327 to 0.138. METEOR and ROUGE-L also decline, from 0.220 to 0.162 and from 0.334 to 0.311, respectively. This is the largest decrease on all four metrics among the tested interventions. Even with the same pedestrian crops and the full semantic memory, the trained decoder relies on the additional identity representation when generating a description.

\section{Conclusion}
\label{sec:conclusion}
We introduced Cross-View SMOT, which links a pedestrian's locations across synchronized cameras to one evolving natural-language description. Our benchmark connects 1,186 camera-specific trajectories to human-verified descriptions for 543 identities. MuSTrack uses a persistent tracking prototype to associate observations and a semantic prototype to retain details from different views. Quality and content routing lets each semantic slot weight the available cameras separately. With the captioner held fixed, replacing CrossMOT trajectories with ours raises CIDEr from 0.3081 to 0.3269. Using all three cameras improves all four description metrics over the strongest individual view for each metric. The camera comparison captures both the extra viewpoints and the additional observations they provide.

\IEEEtriggeratref{28}

\end{document}